\pdfoutput=1
\documentclass{article}

\usepackage[utf8]{inputenc}
\usepackage[T1]{fontenc}
\usepackage{microtype}
\usepackage{graphicx}
\usepackage{booktabs}
\usepackage{array}
\usepackage{xurl}
\usepackage{xcolor}
\usepackage{amsmath,amssymb}
\usepackage{algorithm}
\usepackage{algorithmic}
\usepackage{etoolbox}
\usepackage{placeins}
\usepackage{hyperref}
\usepackage[preprint]{icml2027}
\hypersetup{
  pdftitle={InfiniRUA: Asynchronous Context Compaction for Continuous Robot Use},
  pdfauthor={Yihan Xia, Lele Geng, Zibin Lin, Deen Ma, Jingwen Tong, Fang Liu, Taotao Wang},
  pdfsubject={Preprint}
}

\allowdisplaybreaks

\newcommand{\method}{InfiniRUA}
\newcommand{\hier}{\textsc{Hier.\ Only}}
\newcommand{\flatapec}{\textsc{Flat APEC}}
\newcommand{\flatctrl}{\textsc{Flat + JointCtrl}}
\newcommand{\resetpol}{\textsc{Episode Reset}}
\newcommand{\oraclepol}{\textsc{Goal Oracle}}

\icmltitlerunning{InfiniRUA: Asynchronous Context Compaction for Continuous Robot Use}

\begin{document}

\twocolumn[
\icmltitle{InfiniRUA: Asynchronous Context Compaction for Continuous Robot Use}

\begin{icmlauthorlist}
\icmlauthor{Yihan Xia}{szu}
\icmlauthor{Lele Geng}{thu}
\icmlauthor{Zibin Lin}{szu}
\icmlauthor{Deen Ma}{szu}
\icmlauthor{Jingwen Tong}{szu}
\icmlauthor{Fang Liu}{szu}
\icmlauthor{Taotao Wang}{szu}
\end{icmlauthorlist}

\icmlaffiliation{szu}{College of Electronics and Information Engineering, Shenzhen University, Shenzhen, China}
\icmlaffiliation{thu}{Tsinghua University, Beijing, China}
\icmlcorrespondingauthor{Taotao Wang}{ttwang@szu.edu.cn}

\icmlkeywords{Robot-use agents, context compaction, long-horizon robot deployment, asynchronous control, memory fidelity}

\vskip 0.3in
]

\printAffiliationsAndNotice{}

\begin{abstract}
As a robot-use agent (RUA) moves between tasks, new observations and earlier instructions compete for space in its context window. Waiting for a summary can delay the next action. We present InfiniRUA, a runtime that separates active working memory from completed-task history. It summarizes older records in the background as the agent works on the next task. A joint local--global controller forecasts token growth in the history and full prompt to schedule compaction and bound summary length. Each of four layout and scheduling configurations ran one ten-hour LIBERO session with auxiliary recall prompts and limits of 32,768 input tokens and 16 images per request. Both hierarchical configurations solved 56 of the first 80 matched instances, compared with 49 for both flat configurations. On these instances, elapsed time under adaptive scheduling was 6.2\% shorter with hierarchical history and 24.8\% longer with flat history than under fixed scheduling. Across full sessions, InfiniRUA used 13.4\% fewer logical tokens per success than Flat APEC but completed fewer tasks per hour (7.40 vs. 8.30). In a four-block test with explicit instruction retention, InfiniRUA placed a bowl correctly but cited an outdated instruction.
\end{abstract}

\section{Introduction}
\label{sec:intro}

Robot-use agents (RUAs) use multimodal language models to interpret camera views, issue actions, and respond to execution feedback \citep{tang2026pear,yuan2026openrua}. In continuous robot use, an agent may need information from a previous task to interpret a new instruction \citep{kwon2026memento,dai2026robomme}.

Where should a robot put a bowl when asked to use the previous destination? Both a plate and a stove are visible (Section~\ref{sec:results:memory}). Clearing history can erase the instruction that distinguishes them. Retaining all turns consumes space needed for the next camera views.

Agents can summarize history in the background \citep{chen2026slipstream,liu2026apec} or prepare context transformations in advance \citep{pan2026smoothagent}. Camera views and reasoning accumulate within a task \citep{zhang2026turborua}. Records of completed tasks compete for the same space. How does organizing history by task change when compaction helps?

\begin{figure*}[t]
\centering
\includegraphics[width=0.98\textwidth]{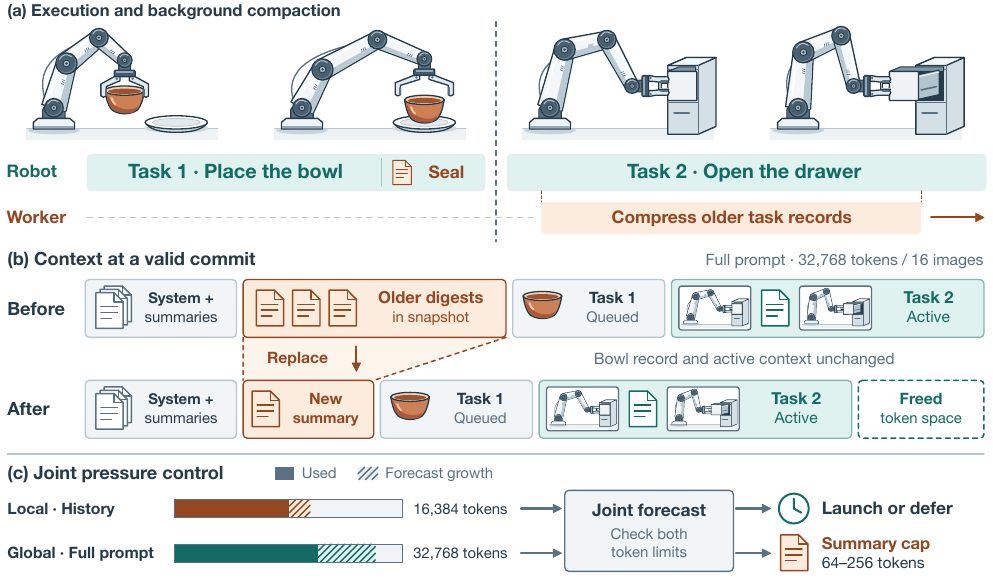}
\caption{\textbf{The robot opens the drawer while the worker summarizes older tasks.} (a) The bowl record stays queued. (b) At a control check, a valid summary replaces only the older digests in its snapshot. The runtime discards stale results. (c) Both growth forecasts inform the launch decision and summary cap. Bars are schematic. See Section~\ref{sec:method:safety} for synchronous fallback.}
\label{fig:arch}
\end{figure*}

We introduce \method{}, a runtime that separates active working memory from completed-task history (Figure~\ref{fig:arch}). It folds older turns within the active task \citep{zhang2026turborua} and restricts background snapshot compaction \citep{liu2026apec} to older task records. The server can reuse an unchanged prefix while its cache entries remain resident \citep{sglang}. A joint local--global pressure controller tracks token growth in history and in the full prompt.

We approximate long-horizon deployment with successive LIBERO tasks \citep{liu2023libero}. Scenes reset while selected context persists. All four combinations of layout and schedule met the input limits in one ten-hour run each.

Both hierarchical policies solved 56 of the first 80 instances versus 49 for both flat policies (Table~\ref{tab:main_10h}). Compared with fixed scheduling, the adaptive runs took 6.2\% less time with hierarchical history and 24.8\% more with flat history. Over ten hours, \flatapec{} led in successes per hour.

Our contributions are threefold.
\begin{itemize}
\setlength{\itemsep}{1pt}
\item \textbf{Task-aware pipelined compaction.} The agent can issue policy requests while a worker summarizes earlier tasks.
\item \textbf{Joint pressure control.} We use both forecasts to set the launch time and summary budget.
\item \textbf{Empirical characterization.} We show how scheduling interacts with layout and why action success can conceal a reference to an outdated goal.
\end{itemize}

\section{Continuous Robot Use}
\label{sec:problem}

We model a deployment of duration $T_{\max}$ as a sequence of independently initialized episodes. The simulator advances only during actions. The agent carries selected context from one episode to the next.

At turn $t$ of task $j$, a frozen multimodal policy reads the current views $o_{j,t}$, the task instruction, and feedback from prior actions. It issues a motion command $a_{j,t}$ and receives feedback \citep{tang2026pear}. The episode ends at turn $T_j$ when the task succeeds, reaches its limit, or terminates for another reason. The runtime selects which records to keep for the next task.

Each policy request must leave room for the current observation. We count the input tokens and images in the prompt $C_{j,t}$ as the model receives it, after any compaction or trimming. The limits are
\begin{equation}
|C_{j,t}|_{\mathrm{tok}} \le W_{\mathrm{glb}}, \qquad |C_{j,t}|_{\mathrm{img}} \le I_{\max}.
\label{eq:budget}
\end{equation}
We impose the same limits of 32,768 input tokens and 16 images on all policies, below the server capacity of 260,096 tokens. Summary requests must also fit the input budget. In the hierarchical layout, a local allocation $W_{\mathrm{loc}}$ within $W_{\mathrm{glb}}$ covers standing instructions, summaries, and completed-task records. An agent can meet these limits by waiting for a summary at every step or by discarding all history. The former costs time and the latter removes information that a future task may require.

We measure logical tokens per success, maintenance time, and successes per hour. Faster agents attempt more tasks, so we also compare success on matched instances. Because standard tasks may be independent, we separately test whether the agent can use an earlier instruction to choose a placement goal.

\section{InfiniRUA Runtime}
\label{sec:method}

A task boundary determines which part of the context the worker may rewrite. The control loop updates working memory at every turn, but only sealed records enter the summary queue. The controller monitors both the queue and the full prompt because either can run out of space.

\subsection{Task-Aware Compaction}
\label{sec:method:hierarchy}

Let $H_{j,t}$ denote the raw observations, reasoning, actions, and feedback through turn $t$ of task $j$. Before final trimming, we assemble the prompt as
\begin{equation}
\tilde{C}_{j,t} = P_{\mathrm{sys}} \oplus S_{j-1} \oplus B_{j-1} \oplus \mathcal{T}(H_{j,t}),
\label{eq:hierarchy}
\end{equation}
where $P_{\mathrm{sys}}$ contains the standing instructions. The prefix $S_{j-1}$ holds summaries of earlier tasks, and $B_{j-1}$ holds short records of completed tasks that still await summarization. The final part, $\mathcal{T}(H_{j,t})$, holds the working history of the current task. Our server can reuse cached computation for a matching prefix \citep{sglang}. The worker never rewrites the current task.

We use the non-generative folding operation of TurboRUA \citep{zhang2026turborua} within the active task. We keep the initial observation, up to four turns marking events such as a grasp inferred from changes in gripper width, and the three most recent turns in full. For other turns, we retain a text record of the observed state and action and remove older images and reasoning. Folding starts after 20 turns or earlier if the prompt exceeds $0.90\,W_{\mathrm{glb}}$ tokens or $I_{\max}$ images.

At the task boundary, we replace the working history with a lossy text record. The resulting digest $\mathcal{D}(H_{j,T_j})$ stores the turn count, the positions of key events, and short sequences of states and actions. Only the separate placement test adds a copy of the user instruction to the digest. We append the digest to the queue, $B_j=B_{j-1}\oplus\mathcal{D}(H_{j,T_j})$, and release the episode's working history. The next task can begin before the worker summarizes the digest.

\paragraph{Snapshot updates.}
\label{sec:method:apec}

The worker can replace older digests in $B$ while the agent continues to update $\mathcal{T}(H_{j,t})$. The local allocation $W_{\mathrm{loc}}=16{,}384$ tokens sets the maintenance thresholds for $P_{\mathrm{sys}}\oplus S\oplus B$. Sealing a task can temporarily push history above this allocation before the next check. In the flat comparison, all turns share one window and $W_{\mathrm{loc}}=W_{\mathrm{glb}}$. The fixed schedule requests a summary at $\rho_{\mathrm{soft}}=0.60$ of the corresponding allocation. The hard threshold is $\rho_{\mathrm{hard}}=0.90$, and the prefix may occupy a fraction $\rho_{\mathrm{pre}}=0.50$.

We use the snapshot protocol of asynchronous progressive compaction (APEC) \citep{liu2026apec}. At check $k$, the worker copies the prefix and a segment of older digests into a snapshot $(S_{\mathrm{snap}},X_{\mathrm{seg}})$. It reserves $W_{\mathrm{tail}}$ tokens for recent records (Appendix~\ref{app:config}) and records the segment endpoint and current revision. After checking the input length, the worker requests up to $s^*$ tokens from the frozen model.

New digests can arrive during summarization. At the first control check after the summary returns, the runtime checks that the revision and source segment still match. It appends a valid summary to $S$ and removes only the records covered by the snapshot. Later records stay queued.

The indices on $S$ and $B$ in Eq.~\eqref{eq:hierarchy} identify the latest completed task. Their contents can change within task $j$ as checks apply summaries. The worker receives a text snapshot with a separate system instruction. In the flat baseline, the serializer replaces images with placeholders. Retiring a segment can therefore free image slots even though the worker never sees the pixels.

In the hierarchical layout, the queue contains only text records. Summarizing them can free tokens, but the number of images in the active task stays the same.

\subsection{Joint Pressure Control}
\label{sec:method:controller}

A fixed occupancy threshold ignores how quickly incoming turns consume the remaining space. We instead estimate how much time remains in two parts of the prompt. The history grows when a task ends, whereas the full prompt can grow at every turn.

For each budget $d\in\{\mathrm{loc},\mathrm{glb}\}$, let $N_d$ count the tokens in use, $b_d$ the tokens the worker can remove, and $o_d$ the formatting overhead for inserting the summary. We count $P_{\mathrm{sys}}\oplus S\oplus B$ locally and the full prompt before trimming globally. We count the new summary as $s$ tokens in both domains, with no local formatting overhead ($o_{\mathrm{loc}}=0$). For the full prompt we reserve $o_{\mathrm{glb}}=64$ extra tokens for message formatting. We set a target $H_d=\alpha\rho_{\mathrm{hard}} W_d$ with $\alpha=0.85$ to reserve space for incoming turns.

We estimate token growth $r_d$ as the larger of the latest rate and its exponentially weighted moving average with weight $\beta=0.30$. For the hierarchical queue, the local rate divides the size of a new digest by the elapsed episode time. For flat history, we divide the number of new history tokens between successive checks by the elapsed time. The global rate uses new foreground tokens over the same interval.

We model summary duration as $T(s)=c_0+c_{\mathrm{tok}}s$. We initialize $c_0$ at 0.15 seconds and $c_{\mathrm{tok}}$ at 0.0152 seconds per token and update the latter from completed jobs. For the cap calculation we floor $c_{\mathrm{tok}}$ at 0.001 seconds per token. Let $G$ be the median of the last five check intervals. For forecasting, we clip the remaining prefix space to $[s_{\min},s_{\max}]=[64,256]$ tokens to obtain $s_{\mathrm{nom}}$.

When the worker is idle and the prefix has space, the controller tests the following conditions. Here $I_t$ counts images before trimming (the trigger is 14 images for $I_{\max}=16$), and $R_t$ indicates that the candidate segment contains at least one image that compaction can remove.
\begin{equation}
\begin{aligned}
&\exists d\in\{\mathrm{loc},\mathrm{glb}\}:\\
&\quad N_d+r_d(T(s_{\mathrm{nom}})+2G)\ge H_d
\quad\text{or}\quad N_d\ge\rho_{\mathrm{soft}}W_d,\\
&\text{or}\quad I_t\ge\lfloor 0.90 I_{\max}\rfloor\quad\text{and}\quad R_t.
\end{aligned}
\label{eq:trigger}
\end{equation}

The controller next chooses a summary length between 64 and 256 tokens. It checks that the prompt can accommodate growth while the worker runs and that replacing the source segment leaves room for a second cycle. For each budget these conditions are
\begin{align}
N_d + r_d \bigl(T(s) + G\bigr) &\le H_d, \label{eq:single_cycle} \\
N_d + 2r_d \bigl(T(s) + G\bigr) - b_d + s + o_d &\le H_d. \label{eq:two_cycle}
\end{align}
The replacement must also save space, so $s+o_d<b_d$. If $N_d+r_d(c_0+G)>H_d$, even a zero-length output would arrive too late and we set $s_d^{\max}=0$.

Otherwise, substituting $T(s)$ gives the following bound, with the first ratio infinite for $r_d=0$.
\begin{equation}
u_d = \min\!\left(
\begin{aligned}
&\frac{H_d - N_d - r_d(c_0 + G)}{r_d c_{\mathrm{tok}}},\\
&\frac{H_d - N_d + b_d - o_d - 2r_d(c_0 + G)}{1 + 2r_d c_{\mathrm{tok}}},\\
&b_d - o_d - 1,\;\; s_{\max}
\end{aligned}
\right).
\label{eq:cap_bound}
\end{equation}
We set $s_d^{\max}=\max(0,\lfloor u_d\rfloor)$ and enforce both budgets and the remaining prefix space through
\begin{equation*}
s^*=\min(s_{\mathrm{loc}}^{\max},s_{\mathrm{glb}}^{\max},\rho_{\mathrm{pre}}W_{\mathrm{loc}}-|S|).
\end{equation*}
We skip the launch if $s^*<s_{\min}$. The runtime checks the hard limits separately (Section~\ref{sec:method:safety}).

\begin{algorithm}[!h]
\caption{Adaptive compaction at a control check}
\label{alg:infinirua}
\begin{algorithmic}[1]
\REQUIRE Context, $(W_{\mathrm{loc}}, W_{\mathrm{glb}}, I_{\max})$, safety factor $\alpha$
\STATE Update domain rates $(r_{\mathrm{loc}}, r_{\mathrm{glb}})$ and interval median $G$; $\mathrm{committed} \gets \mathbf{false}$
\IF{background job done}
  \IF{source IDs, sequence, and revision match the snapshot}
    \STATE Commit the summary to $S$ and refresh $N_{\mathrm{loc}}$; update $c_{\mathrm{tok}}$; $\mathrm{committed} \gets \mathbf{true}$
  \ENDIF
\ENDIF
\IF{$N_{\mathrm{loc}} \ge \rho_{\mathrm{hard}} W_{\mathrm{loc}}$}
  \IF{\textbf{not} $\mathrm{committed}$}
    \STATE Retire pending work and rebuild the prefix synchronously (cap $s_{\mathrm{sync}}=128$)
  \ENDIF
\ELSIF{worker is idle and prefix space remains}
  \STATE Evaluate trigger Eq.~\eqref{eq:trigger} and feasible cap $s^*$ via Eq.~\eqref{eq:cap_bound}
  \IF{trigger holds \textbf{and} $s^* \ge s_{\min}$ \textbf{and} summary input fits}
    \STATE Launch async summarizer with budget $s^*$
  \ENDIF
\ENDIF
\STATE For policy requests, assemble $\tilde{C}_{j,t}$ via Eq.~\eqref{eq:hierarchy} (early fold if $>0.90\,W_{\mathrm{glb}}$ or $>I_{\max}$); enforce Eq.~\eqref{eq:budget} to obtain $C_{j,t}$ (Section~\ref{sec:method:safety})
\end{algorithmic}
\end{algorithm}

\subsection{Budget Enforcement}
\label{sec:method:safety}

The runtime checks for completed work before each policy request and, in the hierarchical layout, after sealing a task. It applies a valid summary first (Algorithm~\ref{alg:infinirua}). If local history reaches $0.90\,W_{\mathrm{loc}}$ and no summary was applied, the agent waits for a synchronous summary of up to 128 tokens. This fallback retires outstanding work, replaces the prefix with a single summary, and keeps a recent tail \citep{liu2026apec}. Each check commits at most one summary.

Before dispatch, the runtime enforces Eq.~\eqref{eq:budget}. It first masks the oldest images above the image limit. If the prompt still exceeds the token limit, it omits the oldest units after the summary prefix from this request. These can include queued task records and active turns. Each user--assistant pair stays intact. The runtime keeps the newest unit and drops old summaries only if necessary. If the request still cannot fit, the runtime rejects it.

\section{Experimental Setup}
\label{sec:setup}
\subsection{Ten-Hour Sessions}
\label{sec:setup:protocol}

We ran each policy once with a ten-hour target on the same LIBERO stream \citep{liu2023libero}. Each request allowed up to 32,768 input tokens and 16 images. Long, Goal, Object, and Spatial each contributed ten tasks with two initial states apiece. Each pass through these 80 instances used a different order shared across policies. Policies started between 98 and 138 of the 600 scheduled attempts.

We inserted a key--value pair every four episodes. Starting at episode 12, we asked the agent every four episodes to include a previously supplied value with its action. Only values introduced at least eight episodes earlier were eligible. All four policies received the same 18 queries at the same positions in the first 80 attempts. Flat histories included these messages. Hierarchical digests had user-note retention disabled. We omit recall scores pending validation of the probe implementation.

Each episode allows 40 turns and 256,000 generated tokens in total, with at most 32,768 generated tokens per turn. We use MuJoCo and robosuite \citep{todorov2012mujoco,zhu2020robosuite}. Simulation advances only during motion. We check the deadline before each turn and compute goodput from actual wall time, including any overrun.

The four runs used separate GPUs and identically configured servers for approximately 40 GPU-hours. We use a frozen PEAR policy \citep{tang2026pear}. Our checkpoint, Qwen3.8-27B-PEAR-Fast, reads two $512\times512$ views from external and wrist cameras, generates a reasoning trace, and issues a motion command at temperature 1.0 (Appendix~\ref{app:config}).

\begin{table*}[!t]
\centering
\caption{\textbf{The hierarchical policies solved more matched instances, while \flatapec{} completed the most tasks per hour.} Each configuration ran once with auxiliary recall prompts (Section~\ref{sec:setup:protocol}). The first 80 instances match across runs. Full sessions include different numbers of attempts and repeats. Goodput counts successes per wall-clock hour. Token counts are in thousands and include cached inputs in full. Violations count requests that exceed the token or image limit.}
\label{tab:main_10h}
\small
\setlength{\tabcolsep}{4pt}
\begin{tabular*}{\textwidth}{@{\extracolsep{\fill}}lrrrrrrr@{}}
\toprule
& \multicolumn{3}{c}{First 80 instances (matched)} & \multicolumn{4}{c}{Full ten-hour session (unmatched)} \\
\cmidrule(lr){2-4}\cmidrule(l){5-8}
Policy & Solved & Success (\%) & Time (h) & Solved/started & Goodput & Tokens/success (K) & Violations\\
\midrule
\flatapec{} & 49/80 & 61.25 & \textbf{6.216} & 83/138 & \textbf{8.30} & 496.1 & 0\\
\flatctrl{} & 49/80 & 61.25 & 7.761 & 56/98 & 5.60 & 586.0 & 0\\
\hier{} & \textbf{56/80} & \textbf{70.00} & 7.606 & 72/105 & 7.18 & 442.5 & 0\\
\method{} & \textbf{56/80} & \textbf{70.00} & 7.134 & 74/106 & 7.40 & \textbf{429.8} & 0\\
\bottomrule
\end{tabular*}
\end{table*}

\subsection{Policy Comparisons}
\label{sec:setup:baselines}

Our $2\times2$ design crosses flat and hierarchical history with fixed and adaptive scheduling. \flatapec{} adapts progressive snapshot compaction \citep{liu2026apec} to a single stream of turns. \flatctrl{} runs our adaptive controller on that same flat representation.

\hier{} folds turns within the current task \citep{zhang2026turborua} and summarizes completed tasks under the fixed schedule. \method{} adds adaptive scheduling to this representation. The layout comparison measures the combined effect of folding, history allocation, and the unit of summarization. It cannot isolate any one of these changes. All four policies support asynchronous summaries.

Both fixed policies use a soft threshold of 60\% and an asynchronous cap of 256 tokens. A successful commit ends the check. The adaptive policies can launch another job at that same check. They also adjust the output cap, forecast token pressure, and test image pressure when the candidate contains removable images. We compare these scheduling rules as a group.

We count every started attempt and score an unfinished final attempt as a failure. For matched comparisons, we sum episode durations over the first 80 attempts. All four runs matched on task ID, initial state index, and the hashes of both opening camera views.

We divide total policy and summary input and output tokens by successes. This logical count includes cached inputs in full. \resetpol{} clears history between tasks. We use it in the two-hour development runs (Appendix~\ref{app:dev}) and to test placement without prior context.

\subsection{Testing Earlier Instructions}
\label{sec:setup:cepgd}

We test cross-episode physical goal dependency (CEPGD) with a bowl. The source instruction specifies a plate in World~A and a stove in World~B. After two or six unrelated tasks, the probe asks for the destination used in the most recent bowl placement. The two delays and worlds yield four diagnostic blocks per policy. Unlike the ten-hour runs, this test explicitly copies the task instruction into each hierarchical digest. The digest omits the outcome.

Each policy encountered the blocks in order B2, B4, B3, B1. Both stove blocks preceded both plate blocks. We score each probe against the assigned source goal even if the source attempt failed. Paired histories can also differ in records from earlier blocks in the session.

Verified pairs share initial camera pixels and simulator states and have valid first responses in both worlds. We require identical system and opening user text except for \oraclepol{}, which receives the destination. For \resetpol{} we also require byte-identical request bodies. Both goals must be false initially. Success requires only the requested goal to hold at the end.

Figure~\ref{fig:cepgd} distinguishes an absent source (L0), a retained source before any intervening task (L1) or after one or more tasks (L2), and a visible summary replacing the entire source (L3). Both delays exclude L1.

Raw episode labels start at zero. Summary headers display record numbers starting at one as episode ranges. We match sources to summaries by record ID. For example, episode 4 corresponds to record 5.

We inspect the first response for the source the agent names. A clean L3 case requires the summary to retain the goal and the response to identify that summary as the basis for its choice. Mentioning an older cue is compatible with this criterion if the response resolves which instruction is current. The citation records what the agent reported. It cannot establish why the agent acted.

\section{Evaluation}
\label{sec:results}
\subsection{Budget Compliance}
\label{sec:results:10h}

All four configurations reached the ten-hour target within both input limits (Table~\ref{tab:main_10h}). No server overflow occurred. All committed summaries passed the snapshot checks (Appendix~\ref{app:hourly}). \method{} solved 74 of 106 attempts. It applied 52 summaries asynchronously, waited for two synchronous fallbacks, and performed 102 emergency trims. Table~\ref{tab:session_detail} details these costs.

With fixed scheduling, the mean prompt at task start fell from 15,598 tokens under \flatapec{} to 9,694 under \hier{}. With adaptive scheduling it fell from 13,914 under \flatctrl{} to 8,641 under \method{}. Across all turns, however, \method{} averaged 17,770 input tokens per request versus 15,835 for \flatapec{} (Table~\ref{tab:app_hourly}).

Counting each masking operation across requests, the flat policies masked 18,274 images under fixed scheduling and 3,008 under adaptive scheduling, compared with zero and four for the hierarchical policies. The respective ranges of summary calls were 305--831 and 41--54.

For \method{}, the two synchronous requests took 5.42 seconds from dispatch to response. The runtime recorded 15.01 seconds for all maintenance checks, including those requests. The fixed hierarchical schedule required only one fallback and 3.02 seconds of maintenance.

\begin{figure*}[!t]
\begin{minipage}[t]{.486\textwidth}
\centering
\includegraphics[width=.99\linewidth]{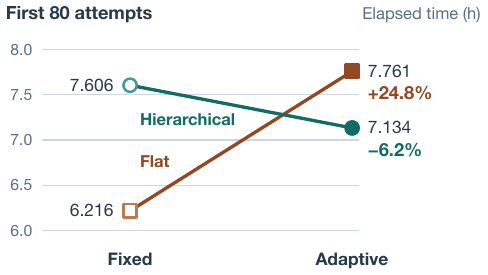}
\caption{\textbf{Elapsed time changed in opposite directions.} Each line connects fixed and adaptive schedules for one layout. Times sum the first 80 matched attempts, including failures. Percent changes use the fixed schedule as the reference.}
\label{fig:interaction}
\end{minipage}\hfill
\begin{minipage}[t]{.486\textwidth}
\centering
\includegraphics[width=.99\linewidth]{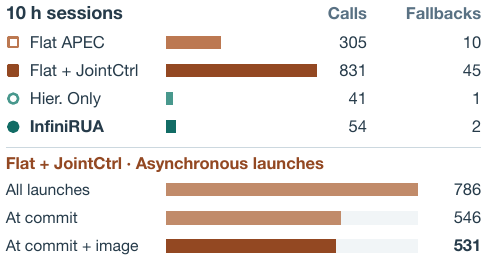}
\caption{\textbf{The adaptive flat policy often relaunched at commit.} Fallbacks are included in total calls. The lower bars show nested counts for \flatctrl{} over the full session. Of 546 launches at commit, 531 met both image conditions in Eq.~\eqref{eq:trigger}.}
\label{fig:diagnostics}
\end{minipage}
\end{figure*}

\subsection{Success and Throughput}

On the first 80 distinct instances, both hierarchical policies solved 56 (70.00\%) and both flat policies solved 49 (61.25\%). The order was identical (Table~\ref{tab:main_10h}). \method{} and \flatapec{} both solved 41 instances and both failed on 16. Only \method{} solved 15 and only \flatapec{} solved 8, a net gain of 8.75 percentage points. Processing these instances took 7.13 and 6.22 hours, respectively.

The exploratory two-sided McNemar test \citep{mcnemar1947note} gives $p=0.2100$ for \method{} versus \flatapec{}. Successive attempts share history, and each policy ran only once. Longer matched prefixes show the same direction but include repeats (Appendix~\ref{app:paired}). Folding and history allocation also vary, so the role of image masking remains unclear.

\flatapec{} completed the most tasks per hour (8.30 versus 7.40 for \method{}). Its 83 successes in 138 attempts came at a lower success rate (60.14\% versus 69.81\%) and higher logical cost per success (496.1K versus 429.8K tokens). This amounts to a 13.4\% reduction for \method{}.

Across the full sessions (Table~\ref{tab:app_hourly}), successful attempts averaged 163.2 seconds for \method{} and 98.5 seconds for \flatapec{}. Across all turns, \method{} generated 42\% more output tokens per turn (1,354.2 versus 952.1) at similar effective rates (63.23 versus 62.34 tokens per second). Mean turn latency was correspondingly higher (21.42 versus 15.27 seconds). The longer responses help explain the latency gap, though the policies attempted different tasks later in the session.

\subsection{Scheduling Across Layouts}
\label{sec:results:interaction}

Across the same 80 attempts, elapsed time rose from 6.216 to 7.761 hours (+24.8\%) with adaptive scheduling on flat history. With hierarchical history it fell from 7.606 to 7.134 hours ($-6.2\%$). Within each layout, both schedules solved the same number of tasks (Figure~\ref{fig:interaction}).

For flat history, total episode time increased by 5,559 seconds and cumulative foreground request latency increased by 5,444 seconds. For hierarchical history, the corresponding decreases were 1,702 and 1,716 seconds. Foreground output grew by 24.4\% in the flat layout and fell by 6.8\% in the hierarchical layout (Table~\ref{tab:app_paired}). Request latency includes any interference from concurrent work. With one run per configuration at temperature 1.0, we cannot separate scheduling effects from sampling variation in foreground output length.

Only the adaptive schedule allows another launch at the check that commits a summary. Over the first 80 attempts, \flatctrl{} launched 461 of 645 asynchronous jobs at such checks. In 387 of those 461 cases, the image trigger fired while all token triggers were inactive. Under \method{}, none of 39 launches coincided with a commit. Replacing text records cannot free image slots.

Figure~\ref{fig:diagnostics} covers the full sessions. With flat history, switching to adaptive scheduling increased summary calls from 305 to 831, synchronous fallbacks from 10 to 45, and maintenance time from 28.23 to 120.40 seconds. For hierarchical history, Table~\ref{tab:session_detail} shows a smaller increase from 41 to 54 calls and from one to two fallbacks.

Compared with \hier{}, \method{} spent more time on maintenance (15.01 vs.\ 3.02 seconds) but used fewer tokens at task start on average (8,641 vs.\ 9,694). Peak summary input fell from 11,673 to 9,209 tokens and emergency trims fell from 129 to 102 (Figure~\ref{fig:pressure}).

Of the 52 asynchronous launches under \method{}, 46 met a soft threshold in at least one domain. Only six relied on a forecast alone. In all eight cases where the cap fell below 256 tokens, the global constraint set the cap. These counts describe the full run. The schedules differ in triggers, relaunch rules, and output caps, so we cannot attribute the 6.2\% time difference to forecasting alone.

\begin{figure*}[!t]
\centering
\includegraphics[width=0.98\textwidth]{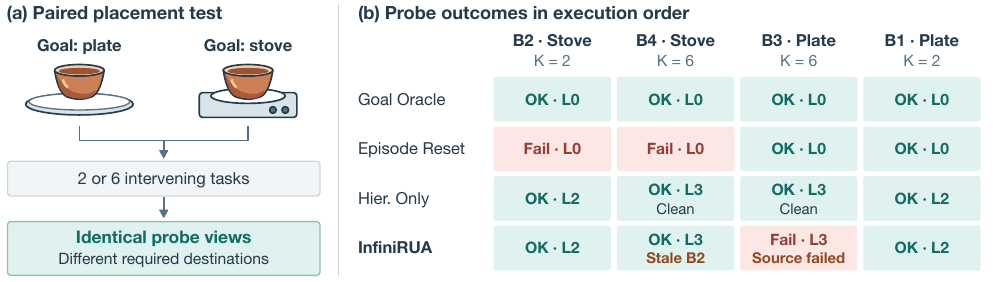}
\caption{\textbf{A correct placement can cite a stale instruction.} (a) Within each pair, the probe views match after $K$ intervening tasks. (b) Columns follow the actual order of the four probes per policy. Teal and red indicate physical success and failure. L0, L2, and L3 describe the available history (Section~\ref{sec:setup:cepgd}). In B4, \method{} cited B2. In B3, the source attempt itself failed.}
\label{fig:cepgd}
\end{figure*}

\begin{table*}[!t]
\centering
\caption{\textbf{Bowl placement in four blocks per policy.} Valid blocks include failed source tasks. Conditional success excludes them. Clean L3 counts responses that identify the relevant summary as the source of the retained goal (Section~\ref{sec:setup:cepgd}). Mutex counts simultaneous satisfaction of both goals. Verified pairs passed the image, state, and applicable request checks in Section~\ref{sec:setup:cepgd}.}

\label{tab:cepgd}
\footnotesize
\setlength{\tabcolsep}{2.3pt}
\begin{tabular}{@{}lccccccccc@{}}
\toprule
Method & Valid & Source & Probe & Probe $\mid$ & Wrong & Mutex & Tier~L3 & Clean & Verified \\
       & Blocks & SR & SR & Source OK & Goal & Viol. & Probes (SR) & L3 & Pairs \\
\midrule
\oraclepol{} & 4/4 & 4/4 & 4/4 (100.0\%) & 4/4 (100.0\%) & 0 & 0 & 0 (--)        & -- & 2/2 \\
\resetpol{}  & 4/4 & 4/4 & 2/4 (50.0\%)  & 2/4 (50.0\%)  & 2 & 0 & 0 (--)        & -- & 2/2 \\
\hier{}      & 4/4 & 4/4 & 4/4 (100.0\%) & 4/4 (100.0\%) & 0 & 0 & 2 (100.0\%)    & 2/2 & 2/2 \\
\method{}    & 4/4 & 3/4 & 3/4 (75.0\%)  & 3/3 (100.0\%) & 1 & 0 & 2 (50.0\%)     & 0/2 & 2/2 \\
\bottomrule
\end{tabular}
\end{table*}

\subsection{Cross-Task Goal Selection}
\label{sec:results:memory}

Can a robot use a goal explicitly stored in a task digest after intervening tasks? In CEPGD, the same initial views required the bowl to go to a plate in one world and a stove in the other (Figure~\ref{fig:cepgd}). \oraclepol{} solved all four probes given the destination. \resetpol{} chose the plate every time, solving only the two plate probes.

\hier{} solved all four probes (Table~\ref{tab:cepgd}). After two intervening tasks, the original digest remained visible. After six, the agent cited the summary containing the requested destination in both probes. In B3, the response identified the more recent plate instruction despite earlier stove references. Both long probes therefore qualify as clean L3 cases.

\method{} solved three of four probes, but neither long probe met the clean L3 criterion. In B3, the source episode reached its 300-step limit after 22 turns. The summary omitted the plate and the agent chose the stove. The probe asked which destination the robot had used, yet the source placement had failed. We scored the assigned plate goal, so this error cannot be attributed solely to memory loss.

Among probes with successful sources, \method{} scored 3/3. In B4, the source task succeeded, but its summary omitted the stove. The agent placed the bowl correctly, yet its response cited the stove instruction from Block~2. Placement alone would have concealed the source error.

Both summaries received the full 256-token allowance. Neither cap was reduced, but the 256-token limit itself may have constrained both summaries. The serializer also shortened input entries in both calls (Appendix~\ref{app:config}). The records show that the goal survived sealing but was absent from the displayed summary. They do not isolate which processing step removed it.

The numbering mismatch between episodes and summary headers may have affected how the agent interpreted task order. Clean L3 measures attribution to a displayed summary, without requiring the original episode number.

\FloatBarrier

\section{Related Work}
\label{sec:related}

\paragraph{Memory in robot-use agents.}
PEAR and Open-RUA use repeated visual feedback to guide robot actions \citep{tang2026pear,yuan2026openrua}. TurboRUA keeps the initial scene, selected events, and recent turns in full and reduces other turns to text \citep{zhang2026turborua}. MEM combines recent video with longer-term text \citep{torne2026mem}. In \method{}, the active task still uses turn-level folding. At the task boundary, one text record replaces the working history and becomes eligible for later compaction.

MEMENTO examines how earlier interactions inform personalized instructions \citep{kwon2026memento}. RoboMME tests memory in manipulation \citep{dai2026robomme}, and RoboMME-Interference inserts unrelated sessions before a query \citep{rathi2026interference}. LongMemEval tests retrieval across conversations \citep{wu2025longmemeval}. Our placement test pairs identical probe views with different histories. We inspect the task record, summary, and reported source separately. These checks reveal when the response cites an older instruction that happens to specify the correct destination.

\paragraph{Asynchronous compaction.}
APEC snapshots a segment, summarizes it in the background, and appends the result to a persistent prefix \citep{liu2026apec}. Slipstream uses subsequent interactions to validate candidate summaries \citep{chen2026slipstream}. SmoothAgent anticipates context transformations \citep{pan2026smoothagent}. Parallel compaction bounds output per block \citep{cim2026parallel}, while Aggron schedules compression during queue stalls \citep{ravi2026aggron}.

MMPact adapts which modalities to retain under a budget \citep{luo2026mmpact}. In our flat layout, replacing an older segment can free image slots. In \method{}, the worker replaces only text records of completed tasks. New images can shorten the time available for compaction even when the worker cannot free an image slot. Our controller forecasts growth in both domains but uses image pressure to trigger a launch only when the candidate contains removable images.

\paragraph{Prefix reuse.}
Serving systems manage cached state across requests \citep{kwon2023vllm,liu2025lmcache}. RadixAttention reuses cached computation for matching prefixes \citep{sglang}. APEC's append operation preserves the existing summary prefix within an epoch \citep{liu2026apec}. We vary the records sent to the same serving system. Counting all input tokens, including cache hits, measures the logical size of requests. Actual compute depends on uncached prefill and decoding.

\section{Discussion and Limitations}
\label{sec:discussion}

The value of continuity depends on what later tasks require. In a two-hour development comparison, \resetpol{} achieved 10.98 successes per hour and \method{} achieved 9.82 (Appendix~\ref{app:dev}). The standard LIBERO stream does not establish how often tasks need earlier instructions.

The placement test introduces an explicit dependency. With only four blocks per policy, we cannot estimate how reliably agents retain goals across tasks. Both stove blocks preceded both plate blocks. This fixed order confounds the goal with session position and gives the second stove probe an older cue for the same goal.

All ten-hour runs included auxiliary recall prompts. None of the 13 attempts ending in a parsing error contained a recall query. Without runs that omit these prompts, we cannot isolate their effects on manipulation or latency.

Each configuration ran once. The schedules differ in triggers, immediate relaunch, and output caps. Independent repeats would quantify session variability. Matched synchronous and reset baselines over ten hours would help isolate the benefit of overlap and the cost of carrying history. The simulator resets between tasks and pauses during inference. The runs leave both persistent scene state and real-time safety untested.

Logical token counts include cached inputs. We did not measure cache hits or GPU savings. A future runtime could branch both requests from the same task prefix and defer replacement until a later task boundary. Evaluating that design would require measuring shared tokens, cache hits, and the delay between summary completion and commit.

\section{Conclusion}
\label{sec:conclusion}

The records eligible for replacement determine which resources compaction can release. In \method{}, summarizing completed tasks frees tokens but leaves every image in the active task untouched. This distinction matters when scheduling compaction as new frames arrive. The placement probes suggest a second design requirement. Linking goals to their source instructions could help an agent identify which request still applies.

\label{maintext:end}

\section*{Impact Statement}
An agent that carries instructions across tasks can act on an outdated goal even when the current scene looks familiar. In one simulated placement probe, the agent cited a destination from an earlier task when the latest summary omitted the destination. A robot operating around people would need a way to confirm which instruction still applies before acting on such a record. We test simulated tabletop tasks. Physical safety and real-time control remain open questions.

\setlength{\bibsep}{2pt plus 1pt minus 1pt}
\renewcommand{\bibfont}{\fontsize{9.8}{11.6}\selectfont}
\begingroup
\let\originalbibitem\bibitem
\renewcommand{\bibitem}[2][]{%
  \ifstrequal{#2}{zhang2023h2o}{\par\newpage}{}%
  \originalbibitem[#1]{#2}}
\bibliography{references}
\endgroup
\bibliographystyle{icml2027}

\onecolumn
\appendix
\section{Runtime Components}
\label{app:inheritance}

Table~\ref{tab:app_inheritance} separates prior work from the components introduced by \method{}. The policy and inference engine stay fixed. Our runtime controls when turns become task records, which records reach the worker, and how many tokens it can generate.

\begin{table}[!ht]
\centering
\caption{\textbf{Sources and roles of the runtime components.}}
\label{tab:app_inheritance}
\footnotesize
\setlength{\tabcolsep}{4.5pt}
\begin{tabular}{@{} >{\raggedright\arraybackslash}p{3.7cm} >{\raggedright\arraybackslash}p{4.2cm} >{\raggedright\arraybackslash}p{7.8cm} @{}}
\toprule
Component & Upstream Source & Adaptation and Role in \method{} \\
\midrule
Frozen Policy and Task Suite & PEAR / LIBERO \citep{liu2023libero,tang2026pear} & Unmodified frozen 27B reasoning policy and manipulation tasks \\
Within-Task Folding & TurboRUA \citep{zhang2026turborua} & Non-generative milestone and recent-turn retention ($\mathcal{T}(H_{j,t})$) \\
Asynchronous Prefix Compaction & APEC \citep{liu2026apec} & Snapshot updates append to $S$ within each epoch. We check the revision and source IDs. \\
Hierarchical Task-Boundary Split & \method{} & Partitioned 16K historical domain over sealed completed episodes $B_{j-1}$ \\
Joint Local--Global Pressure Controller & \method{} & Two-domain deadline forecasts and adaptive decode budget $s^*\in[64,256]$ \\
Prompt Validation & \method{} & Omit old records or turns before dropping summaries \\
Cross-Episode Physical Goal Dependency (CEPGD) & \method{} & Paired probes with identical initial views and simulator states but different histories \\
\bottomrule
\end{tabular}
\end{table}

\section{Two-Hour Sessions}
\label{app:dev}

We ran two shorter comparisons before the ten-hour study (Table~\ref{tab:app_dev}). The first included \resetpol{}. We added background budget accounting before the second and observed no foreground or background violations in that cohort.

\resetpol{} succeeded on 22 of 30 attempts, averaging 1,050 tokens at task start. It completed 10.98 tasks per hour without calling a summarizer. In the same cohort, \method{} succeeded on 20 of 25 attempts. The policies therefore encountered different numbers of tasks. The bowl experiment tests the specific case where a reset removes a necessary instruction.

\begin{table}[!ht]
\centering
\caption{\textbf{Development runs.} Each policy ran for two hours per cohort. Background budget checks were recorded only in the second cohort. Hard fallback is inapplicable to \resetpol{} because it never calls a summarizer.}

\label{tab:app_dev}
\footnotesize
\setlength{\tabcolsep}{3.0pt}
\begin{tabular}{@{}llrrrrrrrr@{}}
\toprule
Cohort & Method & Succ / Start & SR (\%) & Goodput & KTok / Succ & BG Calls & Hard FB & Em.\ Trims & Init Mean / Max \\
\midrule
Cohort~I & \resetpol{} & 22 / 30 & 73.33 & 10.98 & 227.3 & 0 & -- & 37 & 1,050 / 1,081 \\
Cohort~I & \flatapec{} & 17 / 27 & 62.96 & 8.50 & 405.2 & 47 & 2 & 0 & 13,582 / 23,449 \\
Cohort~I & \flatctrl{} & 16 / 22 & 72.73 & 8.00 & 375.0 & 158 & 12 & 0 & 13,345 / 31,052 \\
Cohort~I & \hier{}     & 19 / 24 & 79.17 & 9.40 & 319.5 & 4 & 0 & 23 & 7,123 / 11,566 \\
Cohort~I & \method{}   & 20 / 25 & 80.00 & 9.82 & 290.4 & 11 & 0 & 14 & 6,692 / 9,692 \\
\midrule
Cohort~II & \flatapec{} & 17 / 26 & 65.38 & 8.46 & 406.1 & 53 & 1 & 0 & 13,479 / 21,569 \\
Cohort~II & \flatctrl{} & 16 / 25 & 64.00 & 7.99 & 497.2 & 210 & 11 & 0 & 13,786 / 24,863 \\
Cohort~II & \hier{}     & 17 / 24 & 70.83 & 8.43 & 355.4 & 4 & 0 & 23 & 7,051 / 12,637 \\
Cohort~II & \method{}   & 16 / 22 & 72.73 & 7.98 & 337.6 & 6 & 0 & 14 & 6,641 / 10,987 \\
\bottomrule
\end{tabular}
\end{table}

\section{Exploratory Paired Comparisons}
\label{app:paired}

Table~\ref{tab:app_paired} pairs attempts by position in the common stream. The full comparison stops at the last attempt started by both policies. The first 97 attempts exclude the final wall-clock cutoff in every run. The first 80 exclude repeats.

The choice of endpoint changes the comparison. Against \flatapec{}, \method{} succeeded on seven additional instances in the first 80 and on 13 additional attempts in the first 106. The latter comparison counts repeated instances. Against \hier{}, it succeeded on 74 of the first 105 attempts versus 72 for \hier{}. The overall session rates in Table~\ref{tab:main_10h} include one further attempt for \method{}.

\begin{table}[!ht]
\centering
\caption{\textbf{Outcomes on matched attempts.} Counts give joint successes, successes by the first policy alone, successes by the second alone, and joint failures. Changes use the second policy as the reference. Exact two-sided McNemar tests \citep{mcnemar1947note} are exploratory because attempts share history. We report unadjusted $p$-values.}

\label{tab:app_paired}
\fontsize{8}{9.6}\selectfont
\setlength{\tabcolsep}{3.2pt}
\begin{tabular}{@{}llrrrrrrrr@{}}
\toprule
Horizon & Pair & $K$ & Succ & $\Delta$SR (pp) & 11/10/01/00 & Expl.\ $p$ & Wall $\Delta$ & FG Pr.\ $\Delta$ & FG Comp $\Delta$ \\
\midrule
Full Prefix & \method{} vs.\ \hier{} & 105 & 74 / 72 & $+1.90$ & 66/8/6/25 & 0.7905 & $-0.64\%$ & $-0.68\%$ & $-1.15\%$ \\
Full Prefix & \method{} vs.\ \flatapec{} & 106 & 74 / 61 & $+12.26$ & 52/22/9/23 & 0.0294 & $+13.20\%$ & $+4.01\%$ & $+14.22\%$ \\
Full Prefix & \method{} vs.\ \flatctrl{} & 98 & 67 / 56 & $+11.22$ & 48/19/8/23 & 0.0522 & $-2.99\%$ & $+7.54\%$ & $-1.83\%$ \\
Full Prefix & \hier{} vs.\ \flatapec{} & 105 & 72 / 61 & $+10.48$ & 56/16/5/28 & 0.0266 & $+16.64\%$ & $+6.45\%$ & $+18.36\%$ \\
Full Prefix & \hier{} vs.\ \flatctrl{} & 98 & 67 / 56 & $+11.22$ & 49/18/7/24 & 0.0433 & $-2.37\%$ & $+7.85\%$ & $-0.68\%$ \\
Full Prefix & \flatctrl{} vs.\ \flatapec{} & 98 & 56 / 57 & $-1.02$ & 41/15/16/26 & 1.0000 & $+20.15\%$ & $+0.87\%$ & $+19.55\%$ \\
\midrule
Unique First-80 & \method{} vs.\ \hier{} & 80 & 56 / 56 & $+0.00$ & 50/6/6/18 & 1.0000 & $-6.22\%$ & $-0.60\%$ & $-6.82\%$ \\
Unique First-80 & \method{} vs.\ \flatapec{} & 80 & 56 / 49 & $+8.75$ & 41/15/8/16 & 0.2100 & $+14.75\%$ & $+6.12\%$ & $+15.96\%$ \\
Unique First-80 & \method{} vs.\ \flatctrl{} & 80 & 56 / 49 & $+8.75$ & 41/15/8/16 & 0.2100 & $-8.08\%$ & $+3.81\%$ & $-6.80\%$ \\
Unique First-80 & \hier{} vs.\ \flatapec{} & 80 & 56 / 49 & $+8.75$ & 45/11/4/20 & 0.1185 & $+22.36\%$ & $+6.76\%$ & $+24.44\%$ \\
Unique First-80 & \hier{} vs.\ \flatctrl{} & 80 & 56 / 49 & $+8.75$ & 42/14/7/17 & 0.1892 & $-1.99\%$ & $+4.44\%$ & $+0.01\%$ \\
Unique First-80 & \flatctrl{} vs.\ \flatapec{} & 80 & 49 / 49 & $+0.00$ & 37/12/12/19 & 1.0000 & $+24.84\%$ & $+2.23\%$ & $+24.43\%$ \\
\midrule
Common First-97 & \method{} vs.\ \hier{} & 97 & 67 / 67 & $+0.00$ & 61/6/6/24 & 1.0000 & $-3.40\%$ & $-0.23\%$ & $-3.96\%$ \\
Common First-97 & \method{} vs.\ \flatapec{} & 97 & 67 / 57 & $+10.31$ & 48/19/9/21 & 0.0872 & $+16.29\%$ & $+8.90\%$ & $+17.26\%$ \\
Common First-97 & \method{} vs.\ \flatctrl{} & 97 & 67 / 56 & $+11.34$ & 48/19/8/22 & 0.0522 & $-6.31\%$ & $+6.31\%$ & $-5.27\%$ \\
Common First-97 & \hier{} vs.\ \flatapec{} & 97 & 67 / 57 & $+10.31$ & 52/15/5/25 & 0.0414 & $+20.39\%$ & $+9.15\%$ & $+22.10\%$ \\
Common First-97 & \hier{} vs.\ \flatctrl{} & 97 & 67 / 56 & $+11.34$ & 49/18/7/23 & 0.0433 & $-3.02\%$ & $+6.56\%$ & $-1.36\%$ \\
Common First-97 & \flatctrl{} vs.\ \flatapec{} & 97 & 56 / 57 & $-1.03$ & 41/15/16/25 & 1.0000 & $+24.13\%$ & $+2.43\%$ & $+23.78\%$ \\
\bottomrule
\end{tabular}
\end{table}

\section{Hourly Outcomes}
\label{app:hourly}

Tasks are grouped by start time. No background request failed, no request was refused before dispatch, and no summary was dropped during emergency trimming. All summary updates passed the source checks. Masked image counts across requests were 18,274 (\flatapec{}), 3,008 (\flatctrl{}), 0 (\hier{}), and 4 (\method{}).

\begin{table}[!ht]
\centering
\caption{\textbf{Hourly successes and attempts.} The final four columns in the upper panel count environment termination, parsing errors, the turn limit, and the session cutoff. Mean PT and CT average input and generated tokens over all turns, including those after task start. Eff.\ tok/s divides foreground output by cumulative foreground request time. Cap Hits counts calls reaching the output limit. Trunc. E/R counts entries and reasoning traces shortened when preparing summary inputs. Drop Sum counts summaries removed during emergency trimming.}

\label{tab:app_hourly}
\fontsize{8}{9.6}\selectfont
\setlength{\tabcolsep}{3.5pt}
\begin{tabular}{@{}lcccccccccc|cccc@{}}
\toprule
Method & 0h & 1h & 2h & 3h & 4h & 5h & 6h & 7h & 8h & 9h & \multicolumn{4}{c}{End (env/p/mT/wT)} \\
\midrule
\flatapec{} & 5/10 & 9/14 & 11/18 & 5/10 & 7/11 & 9/14 & 6/11 & 5/9 & 9/15 & 17/26 & 127 & 5 & 6 & 0 \\
\flatctrl{} & 3/6 & 6/8 & 10/17 & 10/15 & 3/7 & 6/10 & 8/11 & 5/9 & 2/7 & 3/8 & 92 & 2 & 3 & 1 \\
\hier{}     & 6/9 & 12/15 & 4/8 & 8/12 & 7/9 & 6/10 & 10/13 & 8/11 & 3/6 & 8/12 & 99 & 3 & 2 & 1 \\
\method{}   & 6/10 & 12/15 & 7/10 & 10/14 & 4/9 & 9/11 & 8/10 & 5/9 & 6/9 & 7/9 & 102 & 3 & 0 & 1 \\
\bottomrule
\end{tabular}

\vspace{4pt}
\fontsize{8}{9.6}\selectfont
\setlength{\tabcolsep}{3.2pt}
\begin{tabular}{@{}lrrrrrrrrr@{}}
\toprule
Method & Turns & Mean PT & Mean CT & Lat (s) & Eff.\ tok/s & Succ / Fail (s) & Cap Hits & Trunc.\ E / R & Drop Sum \\
\midrule
\flatapec{} & 2,301 & 15,835 & 952.1   & 15.27 & 62.34 & 98.5 / 506.0   & 304/305 & 0 / 1,286 & 0 \\
\flatctrl{} & 1,755 & 14,898 & 1,260.6 & 20.10 & 62.71 & 147.5 / 661.1  & 825/831 & 0 / 1,288 & 0 \\
\hier{}     & 1,590 & 18,456 & 1,417.5 & 22.32 & 63.52 & 146.6 / 774.1  & 24/41   & 91 / 0    & 0 \\
\method{}   & 1,651 & 17,770 & 1,354.2 & 21.42 & 63.23 & 163.2 / 747.7  & 54/54   & 97 / 0    & 0 \\
\bottomrule
\end{tabular}
\end{table}

\section{Probe Records and Settings}
\label{app:config}

The ten-hour runs used revision \texttt{4311f84} and the placement test used \texttt{9dec7ed}. For \method{}, calls 2 (B4) and 6 (B3) each allowed 256 output tokens. The serializer shortened three and two input entries, respectively. The 184- and 196-token caps applied to other segments.

\begin{table}[!ht]
\centering
\caption{\textbf{Hardware, serving, and controller settings.} The checkpoint revision and software versions come from the setup inventory.}
\label{tab:app_sysconfig}
\fontsize{8}{9.6}\selectfont
\setlength{\tabcolsep}{5pt}
\begin{tabular}{@{}lll@{}}
\toprule
Subsystem & Parameter & Configured Value \\
\midrule
Hardware & GPUs & $4\times$ NVIDIA L20X (143,771\,MiB each), Driver 570.133.20, TP=1 per arm \\
Serving & Base Checkpoint \& Engine & Qwen3.8-27B-PEAR-Fast (ecde972d2701), 260,096 tokens, FP8 KV, prefix caching \\
Software & Setup versions & vLLM 0.35.0rc1.dev387+gaa151b409, MuJoCo 3.2.3, robosuite 1.4.1 \\
Serving & Sampling \& Seeds & Temperature $1.0$, top-$p$ $0.95$, thinking enabled; serving seed 1216, recall seed 1217 \\
Budgets & Active Context & $W_{\mathrm{glb}}=32{,}768$ tokens, $I_{\max}=16$ images ($512\times 512$ JPEG, 256 tok/img), 40 turns/ep \\
Hierarchy & Intra-Task Window & Keep Turn~1, up to 4 milestone turns, 3 recent turns; fold at 20 turns or $>0.90\,W_{\mathrm{glb}}$ / $>I_{\max}$ \\
Compaction & Soft / Hard Thresholds & $\rho_{\mathrm{soft}}=0.60$, $\rho_{\mathrm{hard}}=0.90$, prefix budget $\rho_{\mathrm{pre}}=0.50$, image trigger $\lfloor 0.90\,I_{\max}\rfloor=14$ \\
Compaction & Tail and forecast & $W_{\mathrm{tail}}=4{,}096$ (hierarchical) or $6{,}553$ (flat), $s_{\mathrm{nom}}$ is free prefix space clipped to $[64,256]$ \\
Pressure Ctrl & Parameters \& Priors & $\alpha=0.85$, $\beta=0.30$, $[s_{\min}, s_{\max}]=[64, 256]$, $s_{\mathrm{sync}}=128$, $c_0=0.15\,\mathrm{s}$, $c_{\mathrm{tok}}=0.0152\,\mathrm{s/tok}$ \\
Evaluation & Campaign Horizon & 36,000 s target. Observed durations ranged from 36,005.81 to 36,105.78 s. \\
\bottomrule
\end{tabular}
\end{table}

\clearpage
\section{Session Diagnostics}
\label{app:sessions}
Tables~\ref{tab:session_detail} and~\ref{tab:first80} separate maintenance and suite outcomes. The first pass uses each instance once. Subsequent passes change the distribution of attempted tasks as policies progress at different speeds.

\begin{table}[!ht]
\centering
\caption{\textbf{Work completed in ten hours.} SR is the success rate and goodput counts successes per hour. KTok/Succ includes all input and output tokens. FG Pr. counts foreground prompt tokens in millions. In row order, foreground outputs totaled 2.191, 2.212, 2.254, 2.236 million tokens and summary inputs and outputs combined totaled 2.552, 4.456, 0.263, 0.233 million. Initial prompts include the opening turn. BG Calls includes synchronous fallbacks (Hard FB), with applied asynchronous summaries in parentheses. Runtime (Rt) times maintenance checks and controller (Ctrl) sums synchronous request latencies. Emergency trims separate history pressure from an oversized episode (Hist/Ep). P95 is the 95th percentile of turn latency.}

\label{tab:session_detail}
\small
\renewcommand{\arraystretch}{1.06}
\setlength{\tabcolsep}{3pt}
\begin{tabular*}{\linewidth}{@{\extracolsep{\fill}}lrrrrrr@{}}
\toprule
Method & Solved / started & SR (\%) & Goodput (/h) & KTok / succ. & FG Pr. (M) & P95 (s) \\
\midrule
\flatapec{} & 83 / 138 & 60.14 & \textbf{8.30} & 496.1 & 36.44 & \textbf{65.29} \\
\flatctrl{} & 56 / 98 & 57.14 & 5.60 & 586.0 & 26.15 & 91.46 \\
\hier{} & 72 / 105 & 68.57 & 7.18 & 442.5 & 29.34 & 93.63 \\
\method{} & 74 / 106 & \textbf{69.81} & 7.40 & \textbf{429.8} & 29.34 & 89.47 \\
\bottomrule
\end{tabular*}

\vspace{5pt}
\begin{tabular*}{\linewidth}{@{\extracolsep{\fill}}lrrrrr@{}}
\toprule
Method & BG calls (applied) & Hard FB & Rt / Ctrl (s) & Trims (Hist / Ep) & Init. mean / max \\
\midrule
\flatapec{} & 305 (295) & 10 & 28.23 / 27.87 & \textbf{2} (2 / 0) & 15,598 / 29,270 \\
\flatctrl{} & 831 (786) & 45 & 120.40 / 113.40 & \textbf{2} (2 / 0) & 13,914 / 30,698 \\
\hier{} & \textbf{41} (40) & \textbf{1} & \textbf{3.02} / \textbf{2.94} & 129 (86 / 43) & 9,694 / 15,934 \\
\method{} & 54 (52) & 2 & 15.01 / 5.42 & 102 (70 / 32) & \textbf{8,641} / \textbf{14,421} \\
\bottomrule
\end{tabular*}
\end{table}

\begin{table}[!ht]
\centering
\caption{\textbf{Success on matched tasks and by suite.} The left columns compare the same 80 instances before any repeats. The right columns cover all ten hours, including repeats. Counts in parentheses give successes and attempts in each suite.}

\label{tab:first80}
\footnotesize
\setlength{\tabcolsep}{4.3pt}
\begin{tabular}{@{}lcccc|cccc@{}}
\toprule
Method & \multicolumn{4}{c|}{Matched Distinct Instances ($K=80$, Zero Repeats)} & \multicolumn{4}{c}{10h Suite SR, Unmatched Attempts (\%)} \\
\cmidrule(lr){2-5}\cmidrule(l){6-9}
 & Succ / 80 & SR (\%) & Wall (h) & FG Comp (M) & Long & Goal & Object & Spatial \\
\midrule
\flatapec{}  & 49 / 80 & 61.25 & \textbf{6.216} & \textbf{1.374} & 32.4 (11/34) & 55.6 (20/36) & 71.9 (23/32) & \textbf{80.6} (29/36) \\
\flatctrl{}  & 49 / 80 & 61.25 & 7.761          & 1.709          & 42.3 (11/26) & 44.4 (12/27) & 71.4 (15/21) & 75.0 (18/24) \\
\hier{}      & \textbf{56 / 80} & \textbf{70.00} & 7.606 & 1.709 & \textbf{44.4} (12/27) & \textbf{70.4} (19/27) & 87.5 (21/24) & 74.1 (20/27) \\
\method{}    & \textbf{56 / 80} & \textbf{70.00} & 7.134 & 1.593 & 42.9 (12/28) & \textbf{70.4} (19/27) & \textbf{91.7} (22/24) & 77.8 (21/27) \\
\bottomrule
\end{tabular}
\end{table}

\begin{figure}[!ht]
\centering
\includegraphics[width=0.98\textwidth]{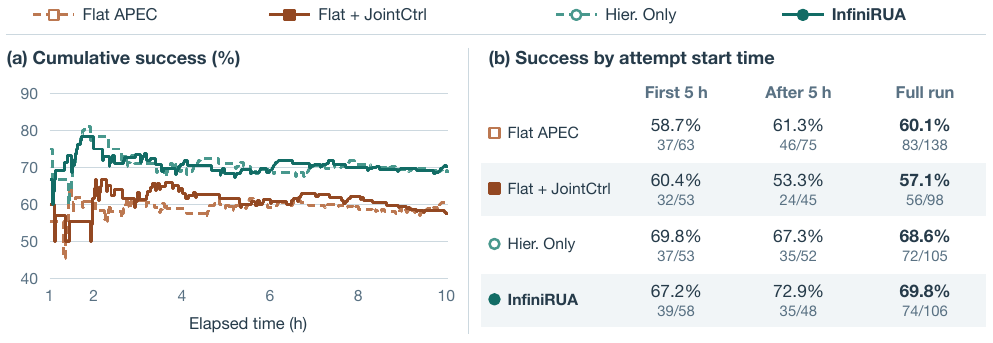}
\caption{\textbf{Success rates over time.} (a) The cumulative rate updates when each attempt ends, counting any unfinished final attempt as a failure. The plot starts at hour one. (b) Each fraction gives successes over attempts grouped by start time before or after hour five. The task mix differs across policies and intervals.}
\label{fig:ten_hour}
\end{figure}

\method{} succeeded on 39/58 attempts in the first half and 35/48 in the second (Figure~\ref{fig:ten_hour}). Differences in the tasks attempted prevent an isolated estimate of the effect of session age.

\clearpage
\section{Summary Budgets}
\begin{figure}[!ht]
\centering
\includegraphics[width=0.98\textwidth]{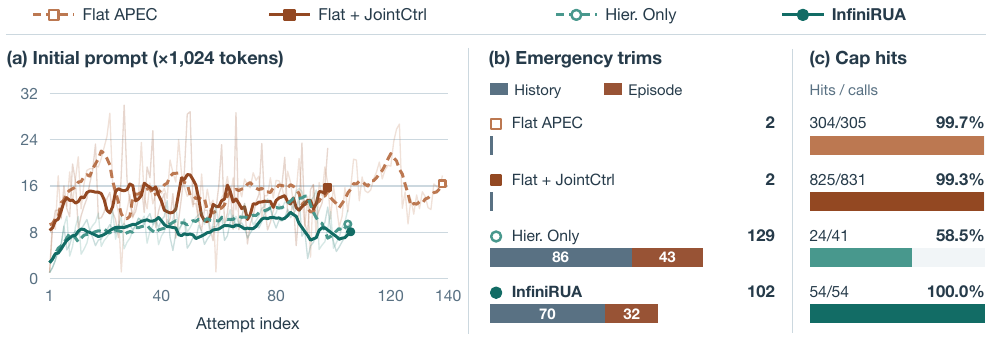}
\caption{\textbf{Prompt size and maintenance over the full sessions.} (a) Thin curves show initial prompt lengths. Heavy curves show centered seven-attempt means with shorter windows at the ends. The full input limit is 32,768 tokens. (b) Emergency trims by cause, on a common count scale. (c) Fraction of summary requests reaching their individual caps, including synchronous fallbacks.}
\label{fig:pressure}
\end{figure}

The worker reached its output cap on all 52 asynchronous calls and both synchronous fallbacks under \method{}, compared with 24 of 41 calls under \hier{} (Figure~\ref{fig:pressure}). The controller reduced the cap below 256 on eight asynchronous calls. Both fallbacks used the fixed 128-token cap.

\section{Policy and Serving Alternatives}
\label{app:context}
\paragraph{Policy and environment.} Language and vision guide action selection \citep{huang2022innermonologue,ichter2023saycan,liang2023cap,singh2023progprompt,brohan2023rt2,huang2023voxposer}. Benchmarks and generalist policies span diverse tasks \citep{yu2019metaworld,liu2023libero,chi2023diffusion,zhao2023act,octo2024,kim2024openvla,nasiriany2024robocasa,black2025pi0,tao2025maniskill3,black2025rtc}. We freeze the policy. Alternatives learn memory or train on longer contexts \citep{wang2026nativemem,kim2026longcontextvla}.

\paragraph{Agent memory.}
Retrieval, reflection, and external memory let agents revisit selected experiences \citep{lewis2020rag,park2023generative,shinn2023reflexion,packer2023memgpt,wang2023voyager,zhong2024memorybank,xu2025amem}. Multi-session tests assess recall \citep{maharana2024locomo,wu2025longmemeval}. Agents can limit inputs via interface commands \citep{yang2024sweagent}, observation masking \citep{lindenbauer2025complexity}, or trajectory folding \citep{ye2025agentfold,su2026refold}. They can also edit a workspace \citep{shao2026clm}, use external state \citep{xiao2026zeromem}, delegate memory \citep{zhang2026comem}, or allocate space across modalities \citep{luo2026mmpact}.

\paragraph{Serving long prompts.}
Kernels, scheduling, and prefix reuse accelerate inference \citep{dao2022flashattention,kwon2023vllm,agrawal2024sarathi,zhong2024distserve,patel2024splitwise,flashattention2,shah2024flashattention3,ye2025flashinfer,qin2025mooncake}. Other systems select cached tokens or pages \citep{zhang2023h2o,liu2023scissorhands,li2024snapkv,tang2024quest,cai2024pyramidkv}, compress cache entries \citep{kang2024gear,kivi}, or reduce transfer costs \citep{liu2024cachegen}. Prompt reuse \citep{gim2024promptcache,gao2024cachedattention} and streaming inference \citep{xiao2024streamingllm,chen2024videollmonline,zhang2025flashvstream} address complementary serving problems.

\end{document}